\documentclass[pdflatex,sn-mathphys-num,iicol]{sn-jnl}

\usepackage{graphicx}%
\usepackage{hyperref}
\usepackage{multirow}%
\usepackage{amsmath,amssymb,amsfonts}%
\usepackage{amsthm}%
\usepackage{mathrsfs}%
\usepackage[title]{appendix}%
\usepackage{xcolor}%
\usepackage{textcomp}%
\usepackage{manyfoot}%
\usepackage{booktabs}%
\usepackage{algorithm}%
\usepackage{algorithmicx}%
\usepackage{algpseudocode}%
\usepackage{listings}%
\usepackage{xcolor}
\usepackage{hhline}
\usepackage{makecell}

\algrenewcommand\algorithmicrequire{\textbf{Input:}}
\algrenewcommand\algorithmicensure{\textbf{Output:}}

\makeatletter
\newcommand{\StateML}[1]{\State\parbox[t]{\dimexpr\linewidth-\ALG@thistlm\relax}{\hangindent=0.5em #1\strut}}
\makeatother

\theoremstyle{thmstyleone}%
\theoremstyle{thmstyletwo}%

\theoremstyle{thmstylethree}%

\begin{document}

\title[SumDiff: Sum-of-Costs Guided Diffusion for Collision-Free Motion Planning]{SumDiff: Sum-of-Costs Guided Diffusion for Collision-Free Motion Planning}


\author*[1]{\fnm{Aysu Aylin} \sur{Kaplan}}\email{aysukaplan@hacettepe.edu.tr}

\author[1]{\fnm{Özgür} \sur{Erkent}}\email{ozgurerkent@hacettepe.edu.tr}

\affil[1]{\orgdiv{Computer Engineering Department}, \orgname{Hacettepe University}, \orgaddress{\city{Ankara}, \country{Turkey}}}


\abstract{
Generating collision-free motions for robotic manipulators in cluttered workspaces remains challenging, especially when the arrangement of obstacles differs from the problems seen during training. Diffusion models address this challenge by learning a general prior over robot trajectories, but this prior does not account for the obstacles of a new scene, so the generated trajectories may still contain collisions. In this study, we propose a diffusion-based motion planning framework in which every trajectory is guided by the gradient of the sum of multiple collision costs. After the iterative guided denoising process, the trajectory with the lowest cost is selected among the generated candidates. This trajectory is then checked for collisions continuously along its whole length, and if collisions remain, only its colliding segments are replaced with paths planned by RRT-Connect, while the waypoints generated by the diffusion model are kept unchanged. We also analyze how the choice among joint configurations that reach the same goal pose affects planning success. Experiments on a large-scale manipulation benchmark, in which none of the test environments, start configurations or goals are seen during training, show that the proposed method achieves the highest success rate among the compared classical, learning-based and diffusion-based methods on every test set. Code is available at: \href{https://github.com/aysukaplan/SumDiff}{https://github.com/aysukaplan/SumDiff}}


\maketitle

\section{Introduction}\label{sec1}

Robotic manipulators are increasingly expected to operate in workspaces that are cluttered, partially structured and different from one task to the next, such as shelves in a warehouse, cabinets in a kitchen or workstations on a production line. In such settings, the robot must move its arm from one configuration to another without touching the surrounding objects, which requires solving a motion planning problem every time the start, the goal or the layout of the workspace changes. For a manipulator with many joints, the space of possible motions is high-dimensional, while the collision-free part of this space can be narrow and fragmented, so finding a feasible motion quickly and reliably remains a central challenge in robotics~\cite{lavalle2006planning}.

Classical planners approach this challenge either by exploring the configuration space with random samples or by iteratively improving an initial trajectory with respect to a cost function~\cite{lavalle2006planning, chomp, storm}. Both approaches require no training data, but they treat every problem independently and therefore do not benefit from the experience gained on earlier problems. Learning-based planners take the opposite view. When a large set of solved problems is available, a neural network can learn from it to propose motions for new problems directly~\cite{motionplanning, motionpolicy}. The weakness of this view is that the learned behavior is tied to the problems seen during training, so a planner that performs well on familiar scenes may fail when the arrangement of obstacles changes.

Diffusion models offer a way to combine the strengths of both views. Instead of learning a direct mapping from a scene to a motion, a diffusion model can learn what feasible robot trajectories look like in general, and the information about a specific scene can be added only at planning time, by steering the generation process with the gradient of a collision cost~\cite{mpd, edmp, gpd}. Because the scene is not part of what the model learns, the same model can in principle be used in environments it has never seen. In practice, however, the quality of this steering depends strongly on the cost that drives it, and prior work has shown that a single type of collision cost is not sufficient to generalize across diverse environments~\cite{edmp}. Moreover, even well-guided trajectories are represented by a set of waypoints, and the straight motion between two collision-free waypoints can still pass through an obstacle. Diffusion-based planners therefore face two limitations, as the guidance they rely on may miss collisions and the trajectories they generate may still collide between waypoints.

\begin{figure}[t]
\centering
\includegraphics[width=\columnwidth]{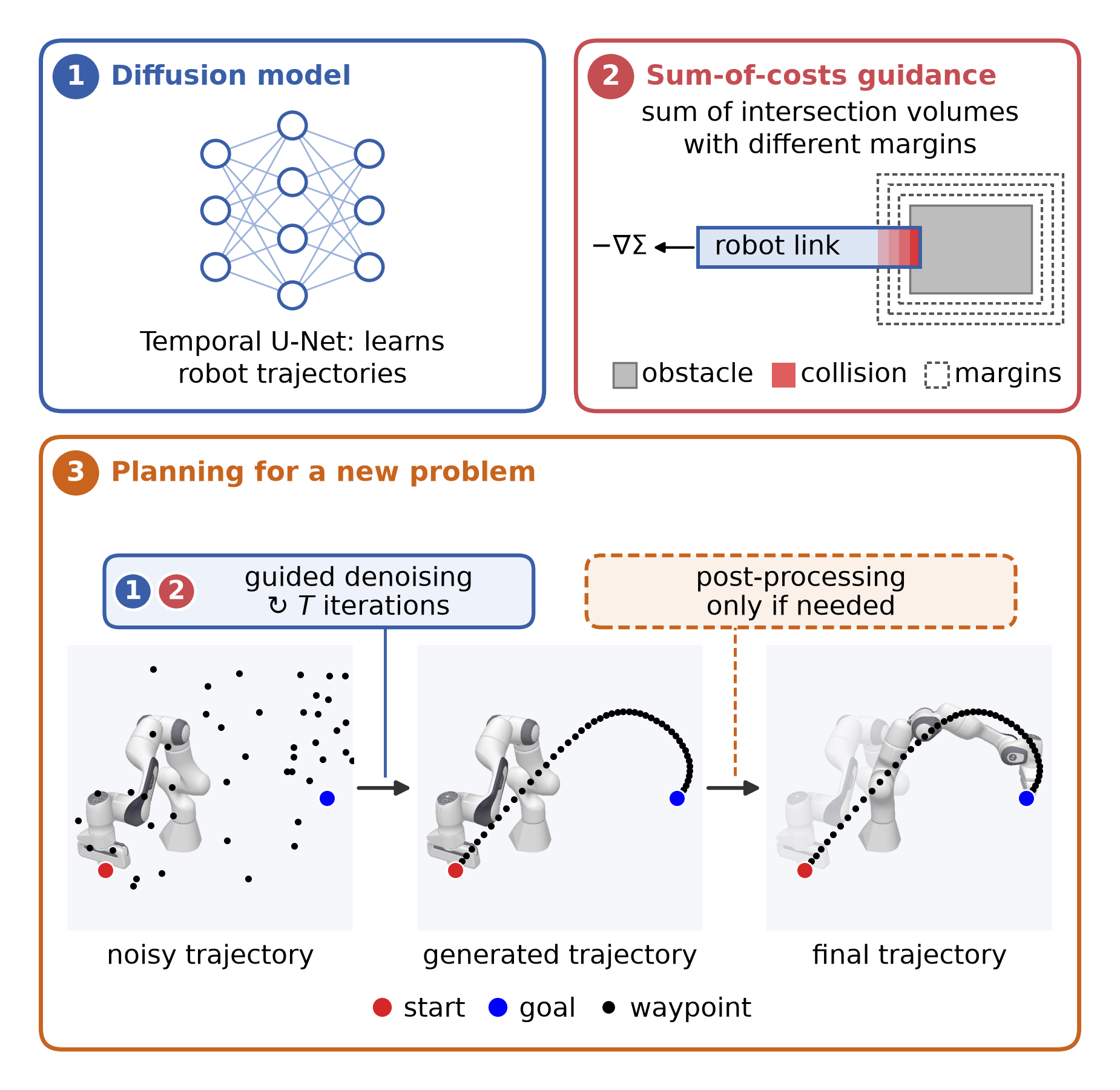}
\caption{Overview of the proposed method. (1) A diffusion model learns the distribution of robot trajectories. (2) At planning time, the denoising process is guided by the gradient of the sum of intersection volumes between the robot links and the obstacles, computed with different obstacle margins. (3) The diffusion model is guided by the sum of costs over $T$ denoising iterations to generate a trajectory, which is post-processed only if collisions remain, giving the final trajectory.}
\label{fig:method}
\end{figure}

In this paper, we address both limitations within a single framework, an overview of which is shown in Fig.~\ref{fig:method}. During generation, every trajectory is guided by the sum of several collision costs with different parameterizations, so that a collision missed by one cost can be detected by another. These costs are computed on the trajectory that the model predicts as its final output at each denoising step, which represents a complete robot motion even when the intermediate trajectory is still dominated by noise. After generation, the waypoints of the lowest-cost trajectory are connected by linear interpolation, and only the segments between two waypoints that collide are replanned in a post-processing step. In this way, the learned model determines the overall shape of the motion, and the post-processing step is used only for local corrections where collisions remain. Since the goal is often given as an end-effector pose that many joint configurations can reach, we also study how the choice among these configurations affects the difficulty of the problem for the diffusion model.

The main contributions of this study are as follows:
\begin{itemize}
    \item A guidance method for diffusion-based motion planning in which every trajectory is steered by the gradient of the sum of multiple intersection volume costs, evaluated on the predicted final trajectory at each denoising step.
    \item A planning framework that combines the global trajectory structure learned by the diffusion model with local post-processing, ensuring that the executed motion, and not only its waypoints, is collision-free, while the waypoints generated by the diffusion model are preserved.
    \item An analysis of the method used to evaluate the motion between waypoints and of the choice of goal configuration, showing that both have a considerable effect on the reported success rate.
\end{itemize}

The remainder of this paper is organized as follows. Section~\ref{sec2} reviews the related work. Section~\ref{sec3} describes the proposed method, Section~\ref{sec4} presents the experimental setup and results, and Section~\ref{sec5} concludes the paper.

\section{Related Work}\label{sec2}
\textbf{Classical Motion Planning.} Robot motion planning is mainly divided into search-based~\cite{a*}, sampling-based ~\cite{Karaman2011SamplingbasedAF, LaValle1998RapidlyexploringRT, 2000RRTconnectAE} and optimization-based methods~\cite{chomp, storm, cuRobo}. Sampling-based planners build a graph or tree of collision-free configurations by randomly sampling the configuration space. Among them, RRT-Connect~\cite{2000RRTconnectAE} grows two trees, one from the start and one from the goal configuration, and attempts to connect them at every iteration. These methods are probabilistically complete, but their planning time increases when planning in high dimensional space specifically in cluttered environments and narrow passages, and the resulting paths are often unnatural and require smoothing.


\textbf{Learning-Based Motion Planning.} These methods train neural networks on trajectories produced by expert planners, so that the networks learn to generate similar motions directly.
 Motion Planning Networks (MPNet)~\cite{motionplanning} encode the environment with a neural network and use a planning network to iteratively predict the next configuration toward the goal, falling back to a classical planner when the predicted path cannot be connected. Similarly, Motion Policy Networks (M$\pi$Nets)~\cite{motionpolicy} learn a policy that generates collision-free motions for a manipulator directly from point cloud observations of the environment. However, these methods depend strongly on their training data, and their performance degrades considerably in environments that differ from it, which limits their adaptation capability.

\textbf{Diffusion Models for Motion Planning.} Diffusion models~\cite{dif2015, ddpm} have rapidly gained popularity in robotics as expressive generative priors that can capture multi-modal distributions, and they have been used both to generate motion plans and to learn control policies~\cite{chi2024diffusionpolicyvisuomotorpolicy, potential-energy-dif}. Their suitability for motion planning comes from two properties: they can represent the many distinct trajectories that solve the same planning problem, and their sampling process can be steered with gradients at inference time \cite{dhariwal2021diffusion}.

Diffuser~\cite{flexible-behavior} first used diffusion models to generate trajectories by iterative denoising, and subsequent works extended this idea by guiding the generation with the gradient of a collision cost at test time~\cite{mpd, edmp, gpd}. Within this line of work, the main differences lie in how the guidance is designed, from a single cost function~\cite{mpd} to an ensemble of cost functions applied to separate groups of trajectories~\cite{edmp}, and in how the trajectory is represented, such as by polynomial coefficients that reduce planning time~\cite{gpd}.
Since the generated trajectories are not guaranteed to be collision-free, several diffusion-based planners refine them after generation~\cite{seo2025presto, cascaded, difseeder}, typically with a post-processing step that can modify the entire trajectory.

In contrast, our method guides the generation process of the diffusion model at inference time with the sum of multiple collision costs and, similar to the fallback strategy of MPNet~\cite{motionplanning}, uses RRT-Connect~\cite{2000RRTconnectAE} only to replace the colliding segments between the generated waypoints.

\section{Method}\label{sec3}

We propose a novel diffusion-based motion planning framework, which first learns the distribution of robot trajectories using an unconditional diffusion model. Since the model is not conditioned on the environment, the environment constraints are introduced only at inference time, where sampling from the model is guided by the gradient of a sum of collision costs computed between the robot and the obstacles. These costs steer the generated trajectories toward the free space of the given environment, allowing the trained model to be used in novel environments without retraining. The diffusion model generates multiple candidate trajectories in parallel, which increases the probability of obtaining at least one feasible solution in cluttered environments. From the set of generated candidates, the trajectory with the minimum cost is selected and utilized in the post-processing step. The complete planning procedure is summarized in Algorithm~\ref{alg:planner}, and each component of the method is explained in detail in the following subsections.

\subsection{Problem Definition}\label{sec3_1}

Let $\mathbf{q} \in \mathbb{R}^N$ denote a joint configuration of the robot, where $N$ is the dimension of the configuration space. We denote by $\mathcal{C}_{\text{free}} \subset \mathbb{R}^N$ the set of configurations in which the robot respects its joint limits and is not in contact or collision with any object in the workspace.

In many manipulation tasks, the goal is specified as a target end-effector pose $\mathbf{x}_{\text{goal}} \in SE(3)$ rather than as a goal configuration. For a kinematically redundant manipulator such as the 7-DoF Panda robot, many configurations reach the same end-effector pose. We therefore consider a set of collision-free goal configurations $\mathcal{Q}_{\text{goal}} = \{\mathbf{q}_{\text{goal}}^{(1)}, \dots, \mathbf{q}_{\text{goal}}^{(G)}\} \subset \mathcal{C}_{\text{free}}$, where each configuration satisfies $f_{\text{FK}}(\mathbf{q}_{\text{goal}}^{(g)}) = \mathbf{x}_{\text{goal}}$ and $f_{\text{FK}}$ denotes the forward kinematics of the robot. Given a start configuration $\mathbf{q}_{\text{start}} \in \mathcal{C}_{\text{free}}$, the motion planning problem is to find a continuous path $\sigma : [0, 1] \rightarrow \mathcal{C}_{\text{free}}$ such that $\sigma(0) = \mathbf{q}_{\text{start}}$ and $\sigma(1) \in \mathcal{Q}_{\text{goal}}$. In other words, the robot must move from the start to the goal configuration without leaving the free space at any point along the motion. In the remainder of this section, $\mathbf{q}_{\text{goal}}$ denotes the goal configuration from $\mathcal{Q}_{\text{goal}}$ that is currently used for planning.

In our framework, the diffusion model represents a trajectory as a fixed-length sequence of $L$ waypoints, $\boldsymbol{\tau} = \{\mathbf{q}_1, \mathbf{q}_2, \dots, \mathbf{q}_L\}$, with the boundary conditions $\mathbf{q}_1 = \mathbf{q}_{\text{start}}$ and $\mathbf{q}_L = \mathbf{q}_{\text{goal}}$. The continuous path corresponding to $\boldsymbol{\tau}$ is obtained by linear interpolation between consecutive waypoints. Such a trajectory is a valid solution only if all of its waypoints lie in $\mathcal{C}_{\text{free}}$ and the motion between every pair of consecutive waypoints is also collision-free, since a trajectory whose waypoints are individually collision-free may still pass through an obstacle between two of them. When this condition is violated for some segments of the generated trajectory, the post-processing step replaces those segments with collision-free sub-paths found by a motion planning algorithm such as RRT-Connect \cite{2000RRTconnectAE}. As a result, the final trajectory may contain a different number of waypoints than $L$, while still satisfying the definition of a valid path given above.

\begin{algorithm}[t]
\caption{Sum-of-Costs Guided Diffusion Planning}\label{alg:planner}
\begin{algorithmic}[1]
\Require Start configuration $\mathbf{q}_{\text{start}}$, goal configurations $\mathcal{Q}_{\text{goal}}$, trained network $\boldsymbol{\epsilon}_\theta$, number of diffusion steps $T = 256$, number of candidates $K = 500$, guidance scale $w = 0.1$, number of waypoints $L = 50$
\Ensure Collision-free trajectory $\boldsymbol{\tau}^*$ or failure
\For{each $\mathbf{q}_{\text{goal}} \in \mathcal{Q}_{\text{goal}}$}
    \State Sample $\boldsymbol{\tau}_T^{(k)} \sim \mathcal{N}(\mathbf{0}, \mathbf{I})$ for $k = 1, \dots, K$
    \For{$t = T, \dots, 1$}
        \ForAll{$k \in \{1, \dots, K\}$ \textbf{in parallel}}
            \State Compute $\hat{\boldsymbol{\tau}}_0^{(k)}$ using \eqref{eq:tau0hat}
            \State Compute $J(\hat{\boldsymbol{\tau}}_0^{(k)})$ using \eqref{eq:sumcost}
            \StateML{Apply gradient guidance  \eqref{eq:guidance} \\ $\tilde{\boldsymbol{\tau}}_t^{(k)} \gets \boldsymbol{\tau}_t^{(k)} - w\, \nabla_{\boldsymbol{\tau}_t^{(k)}} J(\hat{\boldsymbol{\tau}}_0^{(k)})$}
            \StateML{Sample $\boldsymbol{\tau}_{t-1}^{(k)} \sim p_\theta(\boldsymbol{\tau}_{t-1} \mid \tilde{\boldsymbol{\tau}}_t^{(k)})$ using \eqref{eq:reverse}}
            \StateML{Set the first and last waypoints of $\boldsymbol{\tau}_{t-1}^{(k)}$ to $\mathbf{q}_{\text{start}}$ and $\mathbf{q}_{\text{goal}}$}
        \EndFor
    \EndFor
    \State $k^* \gets \arg\min_{k} J(\boldsymbol{\tau}_0^{(k)})$
    \State $\boldsymbol{\tau} \gets \boldsymbol{\tau}_0^{(k^*)}$
    \If{$\boldsymbol{\tau}$ is collision-free}
        \State \Return $\boldsymbol{\tau}$
    \EndIf
    \State $\boldsymbol{\tau}^* \gets \Call{PostProcess}{\boldsymbol{\tau}}$ \Comment{Section~\ref{sec3_4}}
    \If{$\boldsymbol{\tau}^* \neq \textsc{Fail}$}
        \State \Return $\boldsymbol{\tau}^*$
    \EndIf
\EndFor
\State \Return \textsc{Fail}
\end{algorithmic}
\end{algorithm}

\subsection{Trajectory Generation Using Diffusion Models}\label{sec3_2}

We model the distribution of collision-free trajectories with a denoising diffusion probabilistic model (DDPM)~\cite{ddpm}. In this subsection, $t \in \{0, \dots, T\}$ denotes the diffusion step, where $\boldsymbol{\tau}_0$ is a clean trajectory generated by the diffusion model and $\boldsymbol{\tau}_T$ is pure Gaussian noise.
Each $\boldsymbol{\tau}_t \in \mathbb{R}^{L \times N}$ is a trajectory of $L$ waypoints, each consisting of $N$ joint angles, as defined in Section~\ref{sec3_1}.

\textbf{Forward Process.} The forward diffusion process gradually corrupts a clean trajectory $\boldsymbol{\tau}_0$ drawn from the training data by adding Gaussian noise over $T$ steps according to a 
predefined variance schedule $\{\beta_t \in (0, 1)\}_{t=1}^{T}$:
\begin{equation}
    q(\boldsymbol{\tau}_t \mid \boldsymbol{\tau}_{t-1}) = \mathcal{N}\left(\boldsymbol{\tau}_t; \sqrt{1 - \beta_t}\,\boldsymbol{\tau}_{t-1}, \beta_t \mathbf{I}\right).
\end{equation}
Defining $\alpha_t = 1 - \beta_t$ and $\bar{\alpha}_t = \prod_{s=1}^{t} \alpha_s$, the noisy trajectory at any step $t$ can be sampled directly from $\boldsymbol{\tau}_0$ in closed form as
\begin{equation}
    \boldsymbol{\tau}_t = \sqrt{\bar{\alpha}_t}\,\boldsymbol{\tau}_0 + \sqrt{1 - \bar{\alpha}_t}\,\boldsymbol{\epsilon}, \qquad \boldsymbol{\epsilon} \sim \mathcal{N}(\mathbf{0}, \mathbf{I}).
    \label{eq:forward}
\end{equation}
As $t$ approaches $T$, $\bar{\alpha}_t$ approaches zero and $\boldsymbol{\tau}_T$ becomes indistinguishable from isotropic Gaussian noise.

\textbf{Training Objective.} The diffusion model is trained to reverse this corruption by predicting the noise $\boldsymbol{\epsilon}$ that was added to $\boldsymbol{\tau}_0$ in \eqref{eq:forward}. A network $\boldsymbol{\epsilon}_\theta$ with parameters $\boldsymbol{\theta}$ takes the noisy trajectory $\boldsymbol{\tau}_t$ and the diffusion step $t$ as input and is optimized with the following objective
\begin{equation}
    \mathcal{L}(\boldsymbol{\theta}) = \mathbb{E}_{\boldsymbol{\tau}_0, t, \boldsymbol{\epsilon}} \left[ \left\lVert \boldsymbol{\epsilon} - \boldsymbol{\epsilon}_\theta(\boldsymbol{\tau}_t, t) \right\rVert^2 \right],
\end{equation}
where $t$ is sampled uniformly from $\{1, \dots, T\}$. Here we train an unconditional diffusion model. Consequently, it learns a prior over the shape of feasible robot trajectories, while all problem-specific information is introduced only at inference time through the boundary conditions and the cost guidance described in Section~\ref{sec3_3}. 


\textbf{Reverse Process.} Trajectory generation with the trained model is performed by the reverse diffusion process, which starts from a noisy trajectory $\boldsymbol{\tau}_T \sim \mathcal{N}(\mathbf{0}, \mathbf{I})$ and iteratively removes noise from it until a clean trajectory $\boldsymbol{\tau}_0$ is obtained. Each denoising step is defined as
\begin{equation}
    p_\theta(\boldsymbol{\tau}_{t-1} \mid \boldsymbol{\tau}_t) = \mathcal{N}\left(\boldsymbol{\tau}_{t-1}; \boldsymbol{\mu}_\theta(\boldsymbol{\tau}_t, t), \boldsymbol{\Sigma}_\theta(\boldsymbol{\tau}_t, t)\right),
    \label{eq:reverse}
\end{equation}

where $\boldsymbol{\mu}_\theta$ and $\boldsymbol{\Sigma}_\theta$ are the mean and covariance matrix of the Gaussian distribution. As in~\cite{ddpm}, the mean is computed by the network, while the covariance is fixed to $\boldsymbol{\Sigma}_\theta(\boldsymbol{\tau}_t, t) = \sigma_t^2 \mathbf{I}$ with $\sigma_t^2 = \beta_t$. The mean is obtained from the predicted noise as
\begin{equation}
    \boldsymbol{\mu}_\theta(\boldsymbol{\tau}_t, t) = \frac{1}{\sqrt{\alpha_t}} \left( \boldsymbol{\tau}_t - \frac{\beta_t}{\sqrt{1 - \bar{\alpha}_t}}\, \boldsymbol{\epsilon}_\theta(\boldsymbol{\tau}_t, t) \right).
\end{equation}

\textbf{Predicted Clean Trajectory.} At any step $t$ of the reverse process, an estimate of the final generated trajectory can be computed from the noisy trajectory $\boldsymbol{\tau}_t$ and the predicted noise by rearranging \eqref{eq:forward} ~\cite{chung2022diffusion, efron2011tweedie}:
\begin{equation}
    \hat{\boldsymbol{\tau}}_0 = \frac{\boldsymbol{\tau}_t - \sqrt{1 - \bar{\alpha}_t}\, \boldsymbol{\epsilon}_\theta(\boldsymbol{\tau}_t, t)}{\sqrt{\bar{\alpha}_t}}.
    \label{eq:tau0hat}
\end{equation}
Unlike $\boldsymbol{\tau}_t$, which contains a large amount of noise in the early steps of the reverse process, the predicted final trajectory $\hat{\boldsymbol{\tau}}_0$ represents a clean trajectory in the configuration space. For this reason, the collision costs used to guide the generation process are evaluated on $\hat{\boldsymbol{\tau}}_0$, as described in the next subsection.

\subsection{Sum-of-Costs Guided Trajectory Generation}\label{sec3_3}

The diffusion model described in Section~\ref{sec3_2} is unconditional and therefore has no information about the obstacles in the environment. To steer the generated trajectories toward the collision-free space, we guide the reverse diffusion process with the gradient of a collision cost function. This cost is defined as the sum of multiple collision costs with different parameterizations, referred to as the sum of costs.

\textbf{Guided Denoising.} At each diffusion step $t$, the predicted clean trajectory $\hat{\boldsymbol{\tau}}_0^{(k)}$ is first computed from $\boldsymbol{\tau}_t^{(k)}$ using \eqref{eq:tau0hat}, and the collision cost $J(\hat{\boldsymbol{\tau}}_0^{(k)})$ is evaluated on it. The noisy trajectory is then updated in the direction that decreases this cost:
\begin{equation}
    \tilde{\boldsymbol{\tau}}_t^{(k)} = \boldsymbol{\tau}_t^{(k)} - w\, \nabla_{\boldsymbol{\tau}_t^{(k)}} J\big(\hat{\boldsymbol{\tau}}_0^{(k)}\big),
    \label{eq:guidance}
\end{equation}
where $w$ is the guidance scale. Since $\hat{\boldsymbol{\tau}}_0^{(k)}$ depends on $\boldsymbol{\tau}_t^{(k)}$ both directly and through the noise prediction $\boldsymbol{\epsilon}_\theta(\boldsymbol{\tau}_t^{(k)}, t)$, the gradient is computed by backpropagating through the network. The guided trajectory $\tilde{\boldsymbol{\tau}}_t^{(k)}$ is then used in the reverse step \eqref{eq:reverse} to obtain $\boldsymbol{\tau}_{t-1}^{(k)}$. Evaluating the cost on $\hat{\boldsymbol{\tau}}_0^{(k)}$ rather than on $\boldsymbol{\tau}_t^{(k)}$ is particularly important in the early steps of the reverse process, where $\boldsymbol{\tau}_t^{(k)}$ is dominated by noise and does not correspond to a meaningful robot motion, whereas $\hat{\boldsymbol{\tau}}_0^{(k)}$ always represents an estimate of the final trajectory, on which collisions can be measured more accurately.

\textbf{Sum of Costs.} The intersection volume (IV) cost measures collisions at individual waypoints by computing the penetration volume between the bounding boxes of the robot links and the obstacles~\cite{edmp}. Each cost function is defined by its own parameters, such as the amount of obstacle expansion and the clearance distance, so that different instances of the same cost type respond to different collision configurations. As illustrated in Fig.~\ref{fig:method}, an obstacle expanded by a larger margin can produce a cost before the robot reaches the obstacle itself, while a smaller margin penalizes only deeper contact.


We guide the denoising process with the sum of different cost functions using \eqref{eq:guidance}. The total cost for the guidance is computed as the sum of 10 intersection volume costs:
\begin{equation}
    J\big(\hat{\boldsymbol{\tau}}_0^{(k)}\big) = \sum_{j=1}^{10} J_{\text{IV},j}\big(\hat{\boldsymbol{\tau}}_0^{(k)}\big).
    \label{eq:sumcost}
\end{equation}
Because each cost function has a different parameterization, a collision that is not detected by one function may be detected by another. A single cost function can therefore leave some collisions unpenalized, whereas the sum of costs combines their individual detections into a more complete measure of collision. Guiding each candidate with this aggregate cost provides a gradient signal that accounts for a wider range of collisions simultaneously, which increases the number of collision-free candidates obtained from the generation process. 

To increase the probability of obtaining a feasible solution, we run $K$ denoising processes in parallel as a single batch, each starting from an independent noise sample $\boldsymbol{\tau}_T^{(k)} \sim \mathcal{N}(\mathbf{0}, \mathbf{I})$, where $k \in \{1, \dots, K\}$. Since the reverse diffusion process is stochastic, the $K$ processes converge to different trajectories even though they are guided by the same cost function.

\textbf{Boundary Conditions.} After every reverse step, the first and last waypoints of each candidate are replaced by the given configurations, that is, $\mathbf{q}_1^{(k)} \leftarrow \mathbf{q}_{\text{start}}$ and $\mathbf{q}_L^{(k)} \leftarrow \mathbf{q}_{\text{goal}}$. As a result, the denoising process only generates the intermediate waypoints.

\subsection{Final Trajectory Selection and Post Processing}\label{sec3_4}

Once the denoising process is complete, the $K$ generated trajectories are sorted in ascending order of their final cost $J(\boldsymbol{\tau}_0^{(k)})$, and the trajectory with the lowest cost, denoted $\boldsymbol{\tau}$, is selected. Although the cost guidance pushes the waypoints away from obstacles, it does not guarantee that the motion between consecutive waypoints is collision-free. Therefore, the selected trajectory $\boldsymbol{\tau}$ is first checked for collisions along its whole length, with consecutive waypoints connected by linear interpolation in joint space (LERP). If no collision is found, $\boldsymbol{\tau}$ is returned directly. Otherwise, it is passed to a post-processing step.

Post-processing starts by checking each intermediate waypoint of $\boldsymbol{\tau}$ for collision and removing the waypoints in collision. The remaining waypoints, together with $\mathbf{q}_{\text{start}}$ and $\mathbf{q}_{\text{goal}}$, are connected by LERP. Each segment between two consecutive waypoints is then checked. A collision-free segment is kept as it is, and a colliding segment is replanned with RRT-Connect. As a result, the waypoints generated by the diffusion model are never modified. Each of them is either kept or removed, and RRT-Connect replaces only the colliding segments between them. The final trajectory starts at $\mathbf{q}_{\text{start}}$ and ends at $\mathbf{q}_{\text{goal}}$, and it may contain a different number of waypoints than $L$ because of the replanned segments.

\section{Experiments}\label{sec4}

\subsection{Experimental Setup}\label{sec4_1}

\textbf{Dataset and Environment.} All experiments are conducted with a 7-DoF Franka Emika Panda robot in the PyBullet simulator~\cite{pybullet}. We use the M$\pi$Nets dataset~\cite{motionpolicy}, a large-scale benchmark for manipulator motion planning among fixed obstacles. In this dataset, each planning problem is defined by the scene geometry, a start configuration and a target end-effector pose. The hybrid training set contains 3.27 million problems with collision-free trajectories in more than 575,000 environments, which belong to three scene classes of increasing difficulty: a tabletop with randomly placed objects, cubbies and dressers. The cubby class includes both regular and merged cubby scenes, giving four scene types in total. The trajectories in the training set were generated by a hybrid planner that combines AIT*~\cite{ait*} with Geometric Fabrics~\cite{g-fabrics}. We evaluate our method on the three M$\pi$Nets test sets, namely Global, Hybrid and Both, each of which contains 1800 problems. Although these problems belong to the same scene types as the training set, their environments are different from those in the training set and are never seen during training. The three test sets differ in which expert planner was able to solve their problems. The Global test set contains problems solved by the global planner AIT*, the Hybrid test set contains problems solved by the hybrid planner, and the Both test set contains problems solved by both planners. The Global and Hybrid test sets each consist of 600 tabletop, 300 cubby, 300 merged cubby and 600 dresser problems, while the Both test set consists of 600 tabletop, 287 cubby, 313 merged cubby and 600 dresser problems.

\textbf{Goal Configurations.} Each problem in the M$\pi$Nets test sets specifies a start configuration $\mathbf{q}_{\text{start}}$ and a target end-effector pose $\mathbf{x}_{\text{goal}}$, but no goal configuration. The set of goal configurations $\mathcal{Q}_{\text{goal}}$ defined in Section~\ref{sec3_1} is therefore computed with an analytical inverse kinematics solver, which is evaluated for 500 evenly spaced values of the last joint angle to obtain the configurations that reach $\mathbf{x}_{\text{goal}}$. Solutions that are not strictly within the joint limits or that are in collision are discarded, and the remaining ones are sorted by their joint-space distance to $\mathbf{q}_{\text{start}}$. For each goal configuration, a separate denoising run with all $K$ trajectories is performed. We refer to the setting in which at most the $G$ closest goal configurations are tried as top-$G$. For example, in the top-1 setting only the closest goal configuration is used, while in the top-10 setting up to ten goal configurations are tried before the problem is considered unsolved. The results for the top-1, top-3, top-5 and top-10 settings are reported in Section~\ref{sec4_2}.

\textbf{Training Details.} The temporal U-Net described in Section~\ref{sec3_2} is trained on the M$\pi$Nets Hybrid training set. Each training sample is a trajectory of $L = 50$ waypoints in the $N = 7$ dimensional joint space of the robot. The model is trained with $T = 256$ diffusion steps for 10000 steps, using stochastic gradient descent with a learning rate of $0.001$ and a batch size of 2048 on a single NVIDIA RTX A6000 GPU.

\textbf{Implementation Details.} At inference time, $K = 500$ candidate trajectories are denoised in parallel for the given goal configuration. A large number of candidates increases the diversity of the generated trajectories and therefore the probability that the lowest-cost candidate requires little or no post-processing. The guidance scale is set empirically to $w = 0.1$. Consistent with previous studies~\cite{mpd, edmp, gpd}, the start and goal configurations are fixed at the end of every denoising step, as described in Section~\ref{sec3_3}. To compute the collision costs, the robot links and the obstacles are represented by axis-aligned bounding boxes (AABBs). For reproducibility, the random seed is initialized to 42 for the first problem of each scene type and is incremented by one for each subsequent problem of the same type, and the same seed is used for the RRT-Connect planner in post-processing. In the post-processing if more than $12$ waypoints are removed due to a collision, the trajectory is rejected without further planning, since in that case the sampling-based planner, rather than the diffusion model, would determine most of the motion.

\textbf{Evaluation Settings.} A configuration is considered valid if all joints are strictly within their limits and PyBullet reports no contact between the robot and any obstacle or between links of the robot itself. A trajectory can be evaluated in two ways. In waypoint-only evaluation, the robot is placed at each waypoint and checked for collisions, while the motion between consecutive waypoints is ignored. A trajectory that passes this check may therefore still collide with an obstacle between two waypoints, especially when consecutive waypoints are far apart in joint space. In continuous evaluation, each segment between consecutive waypoints is also checked along the straight line in joint space, which is the motion executed by the controller, with at most $0.01$~rad change per joint between consecutive checked configurations. A problem is considered solved if the returned trajectory is valid along its whole length under continuous evaluation, and the success rate is defined as the ratio of solved problems to the total number of problems in the test set.

\textbf{Compared Methods.} We compare our method with three groups of baselines. The first group consists of classical methods, namely Geometric Fabrics~\cite{g-fabrics}, a reactive motion generation method that produces collision-avoiding behavior from geometric policies; CHOMP~\cite{chomp}, a trajectory optimization method that minimizes an obstacle cost and a smoothness cost with gradient descent; and STORM~\cite{storm}, a sampling-based model predictive control framework. The second group consists of the learning-based methods MPNet~\cite{motionplanning} and M$\pi$Nets~\cite{motionpolicy}, which learn to generate motions from expert demonstrations and receive the environment as input. The third group consists of diffusion-based methods. Diffuser~\cite{flexible-behavior} plans by iteratively denoising trajectories with a diffusion model, using guided sampling to steer the generation toward the task objectives. EDMP~\cite{edmp} guides different groups of trajectories with different cost functions, and GPD~\cite{gpd} which performs diffusion in the parametric space of trajectories and is guided by a single cost function. Cascaded Diffusion~\cite{cascaded} uses hierarchical diffusion models for planning. For all learning-based and diffusion-based baselines, we report the performance of models trained on the M$\pi$Nets hybrid training set, except for GPD~\cite{gpd} and Cascaded Diffusion~\cite{cascaded}, whose model was trained on the hybrid and global training sets combined.

\begin{table}[t]
\caption{Comparison of the baselines and the proposed method in terms of success rate (\%). The best results are shown in bold, and the second-best results are underlined.}
\label{tab:method_comparison}
\centering
\begin{tabular}{|l|c|c|c|}
\hline
\textbf{Method} & \textbf{Global} & \textbf{Both} & \textbf{Hybrid} \\
\hline
G.Fabrics~\cite{g-fabrics} & 38.44 & 60.06 & 59.33  \\
STORM~\cite{storm}     & 50.22 & 76.00 & 74.50 \\
CHOMP~\cite{chomp}     & 26.67 & 32.20 & 31.61 \\
\hline
MPNet~\cite{motionplanning}    & 41.33 & 67.67 & 65.28 \\
M$\pi$Nets~\cite{motionpolicy}   & 75.78 & \underline{95.06} & 95.33 \\
\hline
Diffuser~\cite{flexible-behavior} & 68.14  & - & 90.45 \\
EDMP~\cite{edmp}      & 75.93  & 85.06 & 86.13 \\
GPD~\cite{gpd}       & \underline{87.00} & 92.61 & 92.83 \\
Cascaded~\cite{cascaded} & 85.13 & - & \underline{98.00} \\
\hline
\textbf{Ours}  & \textbf{98.00} & \textbf{98.40} & \textbf{98.22} \\
\hline
\end{tabular}
\end{table}

\subsection{Comparison with Baselines}\label{sec4_2}

\begin{figure*}[t]
\centering
\includegraphics[width=0.8\textwidth]{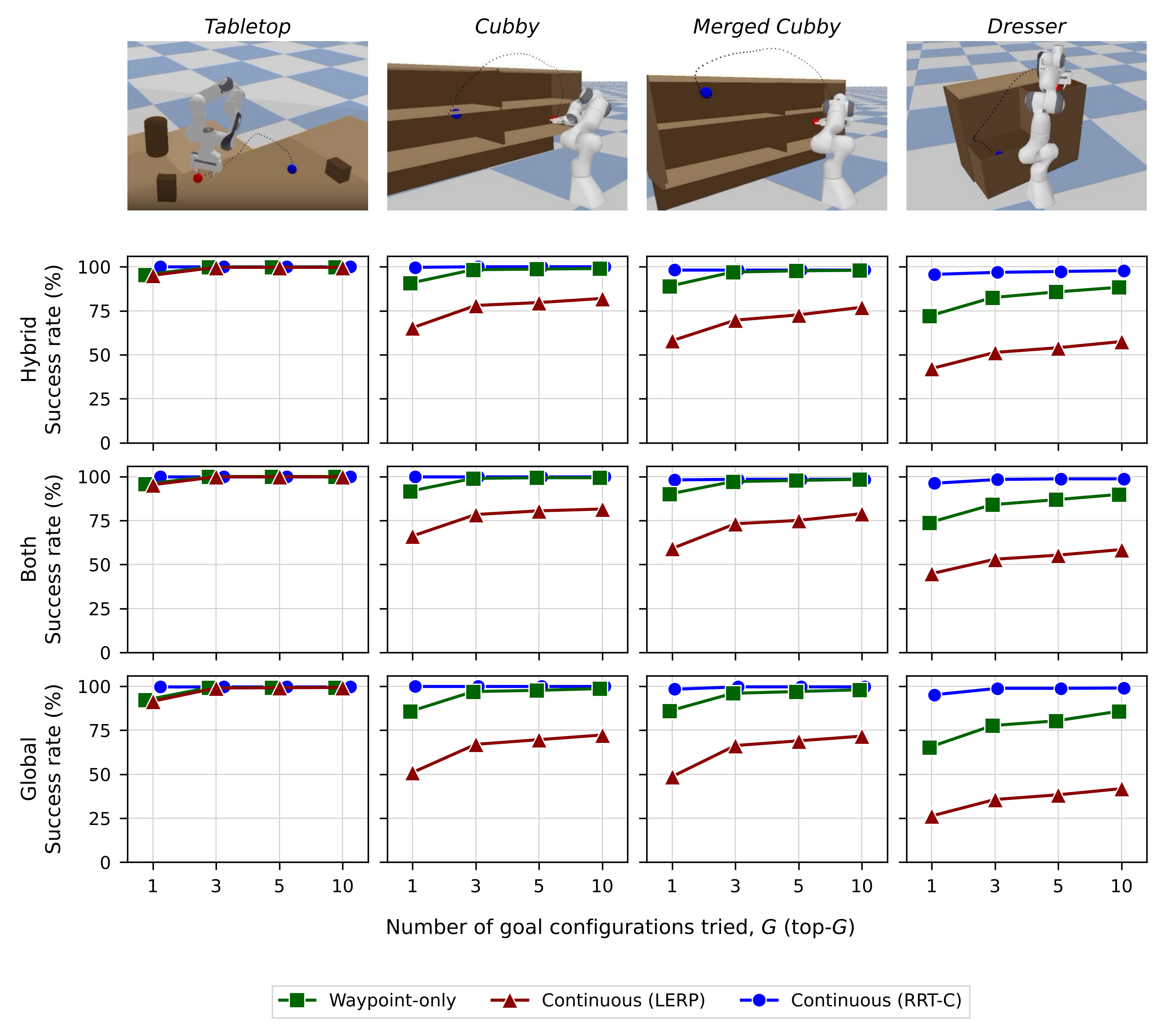}
\caption{Success rate as a function of the number of goal configurations tried (top-$G$) on the Hybrid, Both and Global test sets for each scene type. Waypoint-only evaluation checks collisions only at the waypoints, while continuous evaluation also checks the motion between consecutive waypoints, waypoints connected with LERP and with the proposed post-processing.}
\label{fig:topg}
\end{figure*}

Table~\ref{tab:method_comparison} compares the success rate of the proposed method with the baselines on the three M$\pi$Nets test sets.  The results of the baselines are taken from the original papers, which report them on the same test sets. For a fair comparison with methods that plan toward a single goal, the results of our method are reported for the top-1 setting, in which only the first goal configuration is used, and under continuous evaluation with post-processing. Our method achieves the highest success rate on all three test sets, with 98.00\%, 98.40\% and 98.22\% on the Global, Both and Hybrid test sets, respectively.

The largest improvement is obtained on the Global test set. M$\pi$Nets reaches over 95\% on the Both and Hybrid test sets but drops to 75.78\% on the Global test set. The diffusion-based baselines show a similar drop. GPD and Cascaded Diffusion were trained on the combined hybrid and global training sets and would therefore be expected to perform well on the Global test set, yet they reach only 87.00\% and 85.13\%. In contrast, our method, trained only on the hybrid training set, achieves 98.00\% on the Global test set, 11 percentage points above the best baseline. This supports our claim that guiding an unconditional diffusion model with the sum of costs generalizes to problems outside the training distribution.

\subsection{Ablation Studies}\label{sec4_3}

\textbf{Evaluation Setting and Post-Processing.}
Fig.~\ref{fig:topg} shows the success rate of our method under waypoint-only evaluation and under continuous evaluation without and with post-processing. Comparing these settings reveals that waypoint-only evaluation considerably overestimates the success rate, because it checks only the waypoints and ignores the motion between them. In practice, the simplest way to execute the generated trajectory is to connect consecutive waypoints by linear interpolation (LERP) in joint space. However, these straight segments can still pass through obstacles, even when the waypoints themselves are collision-free. Consequently, when these segments are also checked for collision, the overall top-1 success rate drops from 85.78\% to 66.33\% on the Hybrid test set, from 86.78\% to 67.55\% on the Both test set and from 81.11\% to 55.89\% on the Global test set. To address this problem, the post-processing step connects the waypoints generated by the diffusion model with collision-free segments, keeping the straight segments that are already collision-free and replacing the colliding ones with paths planned by RRT-Connect.

\textbf{Number of Goal Configurations.} 
Fig.~\ref{fig:topg} also shows how the success rate changes with the number of goal configurations tried for each problem. In the top-$G$ setting, if the trajectory planned for the first goal configuration is not valid, planning is repeated with the next goal configuration in the sorted list, up to a maximum of $G$ configurations. For example, under continuous evaluation with LERP, the overall success rate on the Global test set increases from 55.89\% with one goal configuration (G=1) to 71.05\% with ten (G=10). This shows that the choice of goal configuration has a considerable effect on the difficulty of the problem for the diffusion model, since a problem that cannot be solved with one goal configuration can often be solved with another configuration that reaches the same end-effector pose. With post-processing, the effect is smaller, since most problems are already solved with the first goal configuration, and the overall success rate increases from 98.22\% to 99.00\%, from 98.40\% to 99.28\% and from 98.00\% to 99.50\% on the Hybrid, Both and Global test sets, respectively.

\begin{table*}[t]
\small
\caption{Collision rate (CR, \%) and penetration depth (PD, mm) for each test set, scene type and evaluation setting, computed on the lowest-cost trajectory of the first goal configuration ($G = 1$). CR is the percentage of colliding units in a trajectory, averaged over all problems. PD is the mean penetration depth over colliding trajectories only. Bold values indicate the lower of the two settings.}
\label{tab:collision}
\centering
\begin{tabular}{|l|l|c|c|c|c|c|c|c|c|}
\hline
\multirow{2}{*}{\textbf{Test set}} & \multirow{2}{*}{\textbf{Evaluation}} & \multicolumn{2}{c|}{\textbf{Tabletop}} & \multicolumn{2}{c|}{\textbf{Cubby}} & \multicolumn{2}{c|}{\textbf{\makecell{Merged\\Cubby}}} & \multicolumn{2}{c|}{\textbf{Dresser}} \\
\hhline{|~|~|-|-|-|-|-|-|-|-|}
 & & CR $\downarrow$ & PD $\downarrow$ & CR $\downarrow$ & PD $\downarrow$ & CR $\downarrow$& PD $\downarrow$ & CR $\downarrow$ & PD $\downarrow$  \\
\hline
\multirow{2}{*}{Hybrid} & Continuous (LERP) & 0.02 & 0.04 & 0.84 & 9.46 & 1.03 & 12.47 & 2.04 & 16.91 \\
 & Continuous (RRT-C) & \textbf{0.00} & \textbf{0.00} & \textbf{0.01} & \textbf{0.12} & \textbf{0.04} & \textbf{0.56} & \textbf{0.52} & \textbf{1.31} \\
\hline
\multirow{2}{*}{Both} & Continuous (LERP) & 0.01 & 0.02 & 0.78 & 9.95 & 0.96 & 11.78 & 1.69 & 16.63 \\
 & Continuous (RRT-C) & \textbf{0.00} & \textbf{0.00} & \textbf{0.00} & \textbf{0.00} & \textbf{0.05} & \textbf{0.63} & \textbf{0.20} & \textbf{1.59} \\
\hline
\multirow{2}{*}{Global} & Continuous (LERP) & 0.04 & 0.17 & 1.14 & 14.71 & 1.17 & 13.93 & 2.26 & \textbf{24.01} \\
 & Continuous (RRT-C) & \textbf{0.01} & \textbf{0.01} & \textbf{0.00} & \textbf{0.00} & \textbf{0.04} & \textbf{0.71} & \textbf{1.52} & 36.57 \\
\hline
\end{tabular}
\end{table*}

\textbf{Collision Rate and Penetration Depth.}
Table~\ref{tab:collision} reports two measures of collision for the top-1 setting, both computed with continuous evaluation. In this evaluation, each segment between consecutive waypoints is checked and a trajectory is collision-free only if the robot does not collide anywhere along its motion. Continuous (LERP) applies this check to the trajectory generated by the diffusion model, where consecutive waypoints are connected by linear interpolation, and Continuous (RRT-C) applies it to the trajectory obtained after post-processing. The collision rate measures what fraction of a trajectory is in collision. For each trajectory, it is computed as the percentage of segments that contain a collision, and this percentage is then averaged over the test problems. The penetration depth, given in millimeters, measures how deeply the robot penetrates the obstacles and is averaged only over colliding trajectories. Consistent with the success rates, Continuous (LERP) yields the highest collision rates and penetration depths, reaching 2.26\% and 24.01~mm on the dresser scenes of the Global test set, while post-processing reduces both measures in nearly every scene. The penetration depth reflects how severe the remaining collisions are, which explains its higher value for Continuous (RRT-C) on the dresser scenes of the Global test set. Post-processing resolves most collisions in these scenes, and the few remaining ones occur in the most difficult problems, where deep contact could not be avoided.

\section{Conclusion}\label{sec5}
In this paper, we presented a diffusion-based motion planning framework for robotic manipulators that combines cost-guided trajectory generation with local repair by a sampling-based planner. The diffusion model, guided by the sum of multiple collision costs, determines the overall structure of the motion, while the sampling-based planner resolves only the remaining local collisions. Experiments on the M$\pi$Nets benchmark show that the proposed method achieves the highest success rate among the compared methods on all test sets, with the largest improvement on the Global test set, although it is trained only on the hybrid training set. The ablation studies further show that waypoint-only evaluation considerably overestimates the success rate of diffusion-based planners, that the post-processing step resolves most of the collisions between consecutive waypoints, and that the choice of goal configuration has a considerable effect on the difficulty of the problem for the diffusion model. In future work, we plan to evaluate the method on a real robot and to develop strategies that select the goal configuration most likely to lead to a valid trajectory.


\bibliography{sn-bibliography}

\end{document}